\documentclass[10pt]{article}
\usepackage[preprint]{tmlr}
\usepackage{amsmath,amssymb,amsfonts}
\usepackage{graphicx}
\usepackage{booktabs}
\usepackage{float}
\usepackage{hyperref}
\usepackage{url}
\usepackage{microtype}
\hypersetup{hidelinks}
\graphicspath{{figures/}}

\title{\raggedright Algebraic Generalization through Coherent Bridges:\\Grokking as a Delayed Regime\thanks{AI assistance disclosure: The author developed the Training--Learning--Inference (TLI) framework and directed the question, hypotheses, interventions, criteria, and interpretation. OpenAI Codex operationalized the framework, implemented, executed, and validated the experiments, generated figures from archived outputs, and assisted with the manuscript. The author verified the evidence and assumes full responsibility.}}
\author{\name Mian Wang \email wangmian945@gmail.com \\
\addr Wuhan Polytechnic University}
\def\month{12}
\def\year{2026}
\def\openreview{\url{https://openreview.net/forum?id=XXXX}}

\begin{document}
\raggedbottom
\maketitle

\begin{abstract}
Grokking is the temporal order in which training targets become correct first, held-out targets become correct much later, and the fitted training behavior remains available. We test the algebraic process beneath that order on modular arithmetic. A frozen 36-run multiplication intervention preserves sample counts and marginal frequencies while retaining the modular relation, removing every length-three training path to held-out pairs, or randomizing labels. All 12 intact-relation runs reach persistent $99\%$ held-out capability; none of the 24 controls does. A matched 12-run intervention then leaves the bridge system coherent while replacing every product $z$ by the bijective multiplicative label $z^5\bmod97$. Median final capability under these counterfactual labels is $1.0000$ (range $0.5082$--$1.0000$), while median capability under ordinary multiplication is $0.0614$; among targets acquired under the counterfactual labels, $91.43\%$--$93.87\%$ are wrong under ordinary multiplication. In $\mathbb Z_{97}$, each complete nonzero path uniquely determines its held-out product; we call such a path an \emph{algebraically coherent bridge} (ACB). Using only model predictions on known paths, 64 ACBs per held-out target assign highest probability to the true product for every held-out target in all nine measured configurations at training interpolation, while direct capability can remain as low as $0.388$. Exact dense replays then show that, with ACBs intact, the population-wide true-answer score and signed margin rise until held-out capability exceeds $0.95$ in all three primary seeds. Finally, on a fixed Transformer, task, split, seeds, and hence ACB structure, weight decay 1 produces early held-out margin crossing; without weight decay, the margin first moves far below zero, then crosses after 174,000 and 669,000 post-interpolation updates in two seeds and remains negative in the third. Algebraically coherent bridges determine whether ordinary shared updates form a directional functional readout, determine the solution toward which it moves, and move it across its capability boundary; optimization determines the temporal order. Grokking is the delayed, preserving regime of this process and does not require weight decay.
\end{abstract}

\section{From Delayed Generalization to Boundary Crossing}
\label{sec:introduction}

\citet{power2022grokking} observed a small Transformer fit a modular-arithmetic training set near $10^3$ updates while held-out accuracy remained low, then rose sharply much later. The distinctive observation is an order of events: fitted targets first, held-out targets later, with the fitted behavior retained. Work on circuits, representation geometry, competing solutions, and hidden progress describes structures that accompany this trajectory \citep{nanda2023progress,gromov2023grokking,liu2022towards,merrill2023tale,varma2024explaining,barak2022hidden}. Here we ask what ordinary training process makes the held-out crossing possible before asking why the crossing is delayed.

We use the Training--Learning--Inference (TLI) framework \citep{anonymous2027tli}: realized updates produce target-specific finite functional responses, and capability is a boundary decision on a continuous readout. TLI supplies these coordinates; this study asks what gives accumulated held-out responses a correct population direction.

Training and held-out equations have different identities, but they are evaluated by one shared model. An update computed from known equations therefore changes the functional readout of equations absent from the batch. For target $q$ with true answer $y_q$, let
\begin{equation}
\begin{aligned}
s_{t,q}&=\log p_t(y_q\mid q),
&m_{t,q}&=z_{t,q}^{y_q}-\max_{k\ne y_q}z_{t,q}^{k},\\
R_{t,q}&=m_{t+1,q}-m_{t,q},
&C_{t,q}&=\mathbf 1\{m_{t,q}>0\},
\end{aligned}
\label{eq:response}
\end{equation}
where $s_{t,q}$ is the normalized true-answer score, $m_{t,q}$ is the signed functional margin, $R_{t,q}$ is its finite response to update $t$, and $C_{t,q}$ is the capability result. For a target absent from all intervening batches,
\begin{equation}
m_{t+n,q}=m_{t,q}+\sum_{i=t}^{t+n-1}R_{i,q}.
\label{eq:accumulation}
\end{equation}
Held-out acquisition is the boundary crossing $C_{t,q}:0\rightarrow1$. Equation~\ref{eq:accumulation} alone does not determine whether the population response has a direction. Shared parameters provide the transmission channel: an update computed on a known equation changes the readout of an equation absent from the batch. Algebraically compatible bridges give these cross-target responses a common compatible solution. Individual responses may have either sign, but an answer outside that solution cannot satisfy thousands of bridges simultaneously; only the bridge-consistent answer receives cross-path-consistent cumulative support. The direct population readout therefore moves toward the solution encoded by the bridge system in aggregate.

Our argument has three levels. At the structural level, algebraically coherent bridges determine whether training produces a directional held-out readout. At the internal level, true-answer scores rise, signed margins cross zero, and a population of held-out capabilities forms. At the temporal level, Grokking is not a second learning mechanism; it is the delayed, preserving order of these ordinary capability-boundary crossings. TLI supplies the coordinates; this study identifies the source of population direction, its bridge-to-readout dynamics, and the optimization-dependent timing of capability crossing.

\section{Experimental Design}
\label{sec:design}

\subsection{Relation Intervention}
The primary task is the complete modular-97 multiplication table,
\begin{equation}
\mathcal D=\{(a,b,c):a,b\in\mathbb Z_{97},\ c=ab\pmod{97}\},
\qquad |\mathcal D|=9{,}409.
\end{equation}
Every condition contains 4,704 training and 4,705 held-out targets. Relational High retains multiplication under a registered high-mixing split. Incidence Blocked retains multiplication and exactly matched operand and answer frequencies, but partitions the training-incidence graph into two disconnected components so that every held-out pair has zero length-three training paths. Random Label High retains the High input split and exact answer histograms while permuting labels independently within training and held-out partitions.

We executed seeds 101, 202, and 303 at widths 16, 32, 64, and 128 in every condition, yielding 12 runs per condition and 36 runs in total. All models were two-layer, four-head, post-norm decoder Transformers trained with AdamW for 30,000 updates, without accuracy-based early stopping. Optimization used learning rate $10^{-3}$, $(\beta_1,\beta_2)=(0.9,0.98)$, $\epsilon=10^{-8}$, weight decay $0.1$, ten-step linear warmup, and batch size 512. Width is treated only as replication across configurations; no size-dependent claim is made. Appendix~\ref{app:configurations} gives the complete configuration ledger.

Every 500 steps we evaluated all 9,409 targets and stored their logits, margins, and correctness. H99 is the first of three consecutive evaluations with at least $99\%$ held-out capability. For the bridge-to-readout analysis, we restored the initial and final checkpoint of every run and evaluated all models against the true modular products, including models trained on randomized labels. Within every matched width--seed cell, initial parameter tensors are byte-identical across the three conditions.

\subsection{\texorpdfstring{Algebraically Coherent Bridges in $\mathbb Z_{97}$}{Algebraically Coherent Bridges in Z97}}
For a held-out pair $(a,b)$, a complete length-three training path consists of known equations with input pairs $(a,x)$, $(y,x)$, and $(y,b)$. Write their observed products as
\begin{equation}
u=ax,
\qquad v=yx,
\qquad w=yb
\pmod{97}.
\end{equation}
For nonzero $x$ and $y$, $v$ is invertible and the missing product is fixed:
\begin{equation}
ab = u w v^{-1}\pmod{97}.
\label{eq:path-identity}
\end{equation}
We call such an observed determining path an \emph{algebraically coherent bridge} (ACB). It connects an unseen target to known equations whose composition fixes the same answer. A connected held-out pair has many ACBs; Incidence Blocked removes all of them while preserving the single-symbol frequencies seen by the model.

To test whether ACBs only permit held-out acquisition or also select its direction, a counterfactual intervention retains the Relational High input split, model configurations, seeds, optimization, and bridge multiplicity, but replaces each product label $z$ by
\begin{equation}
\phi(z)=z^5\pmod{97},
\qquad
y_{\phi}(a,b)=\phi(ab\bmod97).
\label{eq:counterfactual-map}
\end{equation}
Because $\gcd(5,96)=1$, $\phi$ is bijective on $\mathbb Z_{97}$ and multiplicative: $\phi(uwv^{-1})=\phi(u)\phi(w)\phi(v)^{-1}$. The same paths therefore remain algebraically coherent but determine counterfactual rather than ordinary products. The two label systems differ on 4,416 of 4,705 held-out targets ($93.86\%$). Initial model tensors are byte-identical to the matched intact-ACB and random-label runs. All 12 counterfactual runs use the same 30,000-update horizon, and every saved checkpoint is evaluated under both label systems.

The original group comparison and replay criteria were frozen before their formal execution. The counterfactual map, model matrix, and horizon were frozen before counterfactual training; target identity among acquired outputs is reported separately from persistent H99.

\subsection{Population Functional-Readout Dynamics}
The internal-dynamics experiment uses the completed Relational High multiplication runs. Width 64 and seeds 101, 202, and 303 are primary; widths 32 and 128 provide registered path-consensus replications without a size-dependent claim. We evaluate initialization, first exact training interpolation (T100), first held-out 50\% and 95\% acquisition (H50 and H95), and the final checkpoint.

For every held-out target, we deterministically sample 64 complete nonzero ACBs. The model's own 97-way distributions on the three known equations are pushed through $c=uwv^{-1}\pmod{97}$ and averaged into a path-consensus distribution. Held-out labels are not used to construct it. We measure its entropy and maximum probability, together with Jensen--Shannon divergence between this consensus and the model's direct held-out distribution.

From T100 through H95 in each primary run, we restore parameters, Adam state, batch order, and RNG state and replay the original training trajectory. Every 50 updates we evaluate all 4,705 held-out identities and retain $s_{t,q}$, the correct and strongest-competing logits, $m_{t,q}$, and $C_{t,q}$. The formation cohort contains targets with $C=0$ at T100 and $C=1$ at H95. Persistent acquisition is the first of five consecutive correct evaluations, and each eligible target is aligned from 1,000 updates before through 1,000 updates after that event.

\subsection{Fixed-Model Timing Control}
We then used the exact modular-97 division table and source-ordered 50/50 split of \citet{power2022grokking}. Both regimes used the two-layer, four-head, width-128 post-norm Transformer, the same split and seeds, learning rate $10^{-3}$, $(\beta_1,\beta_2)=(0.9,0.98)$, $\epsilon=10^{-8}$, ten-step warmup, and batch size 512. One regime used weight decay 1 for 100,000 updates and evaluation every 500 steps. The second used no weight decay for 1,000,000 updates and evaluation every 1,000 steps, matching the long-horizon Figure-1 regime. With zero decay, the registered AdamW implementation is identical to Adam. The task, split, and algebraic bridge structure are identical across regimes; the comparison changes only the optimization path. We retain mean held-out signed margin as the continuous readout beneath each capability event.

For accuracy level $q$, $T_q$ and $H_q$ are the first of three consecutive evaluations at or above $q$ on training and held-out targets. The delay is $\Delta_q=H_q-T_q$. The registered long-delay event requires exact training interpolation, persistent held-out $50\%$ and $95\%$ crossings, at least 100,000 steps between T100 and H50, and median training accuracy at least $0.99$ through H50.

\section{Results}
\label{sec:results}

\subsection{Algebraically Coherent Bridges Determine Whether Capability Forms}
\label{sec:relation-result}

\begin{figure}[H]
\centering
\includegraphics[width=0.98\linewidth]{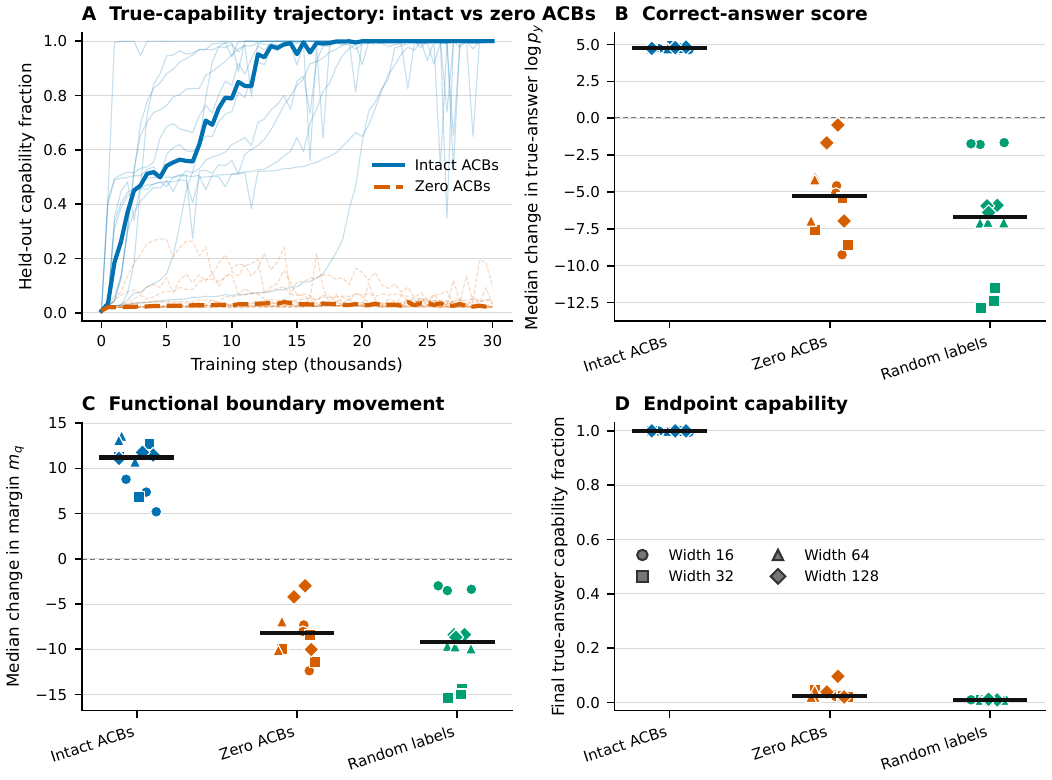}
\caption{Bridge condition controls the functional-readout chain. (A) All 12 intact-bridge and 12 zero-bridge true-label trajectories; bold lines are condition medians and thin lines are individual runs. Random-label trajectories are omitted from this panel because their archived time series score randomized labels. (B--D) All 36 runs evaluated against true multiplication answers: run-level median change in true-answer log probability, run-level median change in signed margin, and final capability fraction. Marker shape identifies width; horizontal bars are medians.}
\label{fig:relation}
\end{figure}

With the modular relation intact, all 12/12 runs reach persistent H99 and the median final held-out capability is $1.0000$ (range $0.9943$--$1.0000$). Removing every length-three path yields 0/12 H99 events and a median final capability of $0.0230$ (range $0.0206$--$0.0965$). Random labels also yield 0/12 H99 events and a median of $0.0100$ (range $0.0091$--$0.0123$). The full functional readout separates in the same direction. Median true-answer log probability rises in every intact run and falls in every control condition at the run level; signed margins show the same separation (Figure~\ref{fig:relation}; Table~\ref{tab:relation}).

In all 12 matched width--seed cells, the intact condition exceeds both controls in true-answer score change, margin change, and final capability. The minimum matched final-capability gap is $0.9035$ against zero ACBs and $0.9849$ against random labels. Raw correct logits can rise in a control, but competing logits rise faster; normalized true-answer score and signed margin therefore fall. The random-label condition retains the High input relation while destroying algebraic compatibility, separating mere connectivity from coherent bridges.

\begin{table}[H]
\centering
\caption{Bridge-to-readout intervention. Continuous entries are run-level medians, reported as median [range] over 12 runs.}
\label{tab:relation}
\vspace{0.4em}
\footnotesize
\begin{tabular}{lrrrrr}
\toprule
Condition & Runs & H99 & Final $C$ & $\Delta s$ & $\Delta m$ \\
\midrule
Intact ACBs & 12 & 12/12 & 1.0000 [0.9943, 1.0000] & $+4.742$ [$+4.651$, $+4.894$] & $+11.207$ [$+5.206$, $+13.599$] \\
Zero ACBs & 12 & 0/12 & 0.0230 [0.0206, 0.0965] & $-5.263$ [$-9.258$, $-0.459$] & $-8.204$ [$-12.374$, $-2.978$] \\
Random labels & 12 & 0/12 & 0.0100 [0.0091, 0.0123] & $-6.717$ [$-12.862$, $-1.653$] & $-9.154$ [$-15.348$, $-2.982$] \\
\bottomrule
\end{tabular}
\end{table}

The blocked condition still exposes both operand vocabularies and the complete answer vocabulary. The left and right operands share one token vocabulary, and 2,352 of its 4,705 held-out pairs (49.99\%) have their transposed input in training. Yet final capability on this transpose-seen subset has run-level median $0.0251$, compared with $0.0208$ on the remaining targets. Seeing $b\times a$ therefore does not make the model reliably produce $a\times b$. The logits are not static: in blocked runs the run-level median correct-logit change is $+7.97$, but the strongest competitor rises by $+17.02$, so relative score and margin move in the wrong direction. With intact ACBs, the corresponding changes are $+21.91$ and $+11.47$. Coherent paths, rather than symbol exposure or the commutative counterpart alone, organize ordinary updates into the correct functional ordering. Final training accuracy has median $100.00\%$ in the blocked condition and $99.86\%$ under random labels; the complete convergence ledger is in Appendix~\ref{app:aggregate-ledger}.

\paragraph{Counterfactual bridges control the direction of acquisition.}
Nine of the 12 counterfactual runs reach persistent H99 within 30,000 updates. Across all 12, final capability under the counterfactual bridge solution has median $1.0000$ (range $0.5082$--$1.0000$), whereas capability under ordinary multiplication has median $0.0614$ (range $0.0499$--$0.0614$). Even in the two least complete runs, counterfactual capability reaches $0.5082$ and $0.7090$ while ordinary-product capability remains $0.0499$ and $0.0570$. Among the targets each model has acquired under the counterfactual labels, $91.43\%$--$93.87\%$ are wrong under ordinary multiplication. Across 121 saved checkpoints, 107 have counterfactual capability at least $0.20$; at every such checkpoint, at least $87.74\%$ of acquired targets are wrong under ordinary multiplication, whose capability never exceeds $0.0627$. The bridge system therefore controls not only whether held-out capability forms but also the solution toward which it forms (Appendix~\ref{app:counterfactual-direction}).

\subsection{Coherent Bridges Direct the Population-Level Functional Readout}
\label{sec:path-result}

\begin{figure}[!t]
\centering
\includegraphics[width=0.88\linewidth]{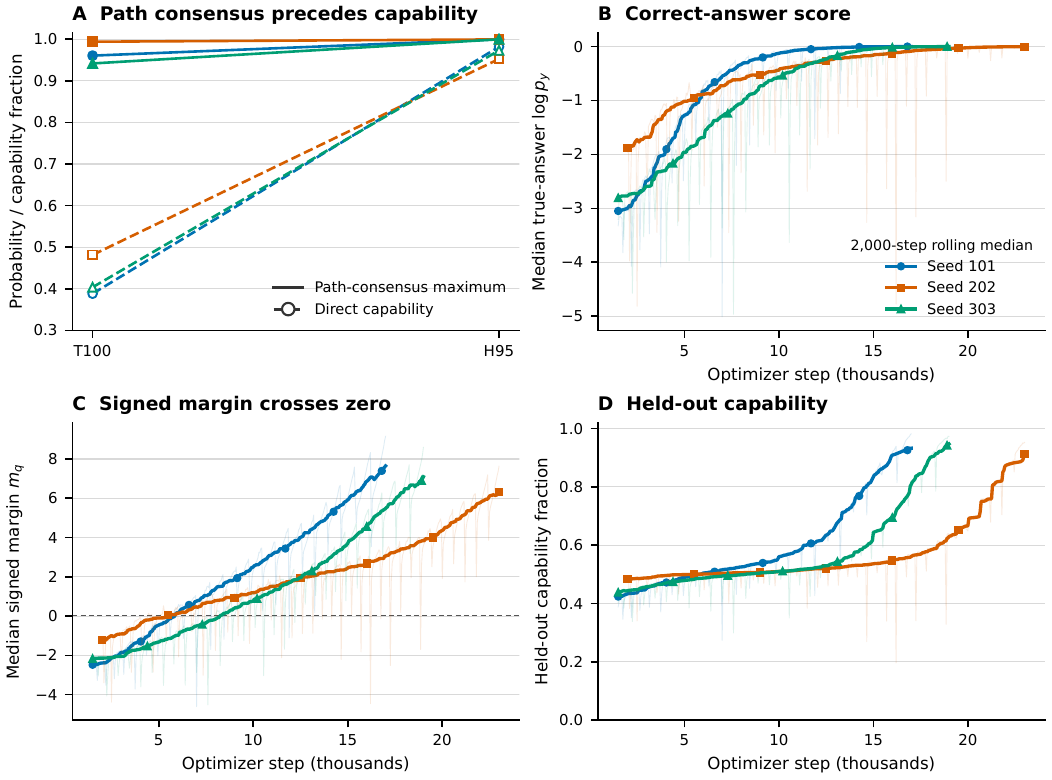}
\caption{ACB-conditioned population functional-readout formation in the three primary width-64 runs. (A) Model-predicted ACB consensus is already sharp at exact training interpolation, while direct capability remains below $0.5$; both approach one by H95. (B--D) Population median true-answer log probability, median signed margin, and held-out capability fraction from the exact T100-to-H95 replay. Faint lines retain every 50-update evaluation; emphasized lines are centered 2,000-update rolling medians with truncated edge windows. All 4,705 held-out targets and all three runs are retained.}
\label{fig:responses}
\end{figure}

The dense replay resolves the temporal interior of the causal separation in Section~\ref{sec:relation-result}. Across the 12 intact-ACB runs, endpoint true-answer score and margin changes are positive; across all 24 zero-ACB and random-label controls they are negative, and the zero-ACB capability trajectory remains near zero (Figure~\ref{fig:relation}). With ACBs intact, the three primary runs at T100 have mean path-consensus maximum probabilities $0.9606$, $0.9941$, and $0.9418$, while their direct capability fractions are only $0.3881$, $0.4814$, and $0.4036$. Thus the known equations already imply a sharp population-level answer distribution before the model directly realizes that distribution on most held-out inputs.

The direction of this distribution is fixed by algebraic overdetermination. Every held-out target in the intact split has 1,076--1,223 complete ACBs (mean 1,141.8), and all compatible paths determine the same product through Equation~\ref{eq:path-identity}. At T100, the consensus top answer is the true product for all 4,705 held-out targets in each of the nine width--seed configurations. Across those runs, mean consensus mass on the true product ranges from $0.8359$ to $0.9983$, whereas the mean strongest incorrect mass ranges from $0.00021$ to $0.04862$ (Appendix~\ref{app:bridge-direction-audit}). An incorrect answer may receive movement from shared training, but it cannot satisfy the family of bridge equations simultaneously. The bridge family therefore selects the correct relative ordering before the direct query realizes it.

The strongest incorrect numeric answer is also not a fixed alternative. Between T100 and H95, its identity changes for $92.07\%$, $90.86\%$, and $90.03\%$ of held-out targets in the three primary runs. Absolute correct and competing logits may both rise as the shared representation and output scale change; the invariant event is their ordering. With intact ACBs, the correct logit rises more and the population margin moves positive. Without ACBs, the strongest incorrect logit rises more and the margin moves negative. The mechanism is the accumulated constraint of a redundant bridge system, not an isolated positive impulse from one path.

The exact dense replays expose how that direct realization forms. From T100 to H95, median true-answer log probability increases by $3.304$, $1.840$, and $3.159$, and median signed margin increases by $10.718$, $7.668$, and $10.085$. The formation cohorts contain 2,794, 2,217, and 2,680 targets; every target in every cohort has higher true-answer log probability at H95 than at T100. The direction recurs in four fixed target subsets in all three seeds.

Aligning persistent acquisitions to their own boundary-crossing time gives the same population transition. Five hundred updates before versus after acquisition, median true-answer log probability moves from $-2.047$ to $-0.645$, $-1.756$ to $-0.934$, and $-1.957$ to $-0.637$; median margin moves from $-1.435$ to $+0.594$, $-1.060$ to $+0.103$, and $-1.334$ to $+0.614$. Capability fraction over the aligned targets rises from $0.091$--$0.147$ to $0.526$--$0.663$. At H95, mean direct-to-consensus Jensen--Shannon divergence has fallen to $0.0155$, $0.0373$, and $0.0209$. Ordinary updates therefore produce a directional population readout: true-answer score rises, margin crosses zero, and held-out capability forms.

\subsection{Optimization Determines the Temporal Order}
\label{sec:timing-result}

\begin{figure}[!t]
\centering
\includegraphics[width=0.98\linewidth]{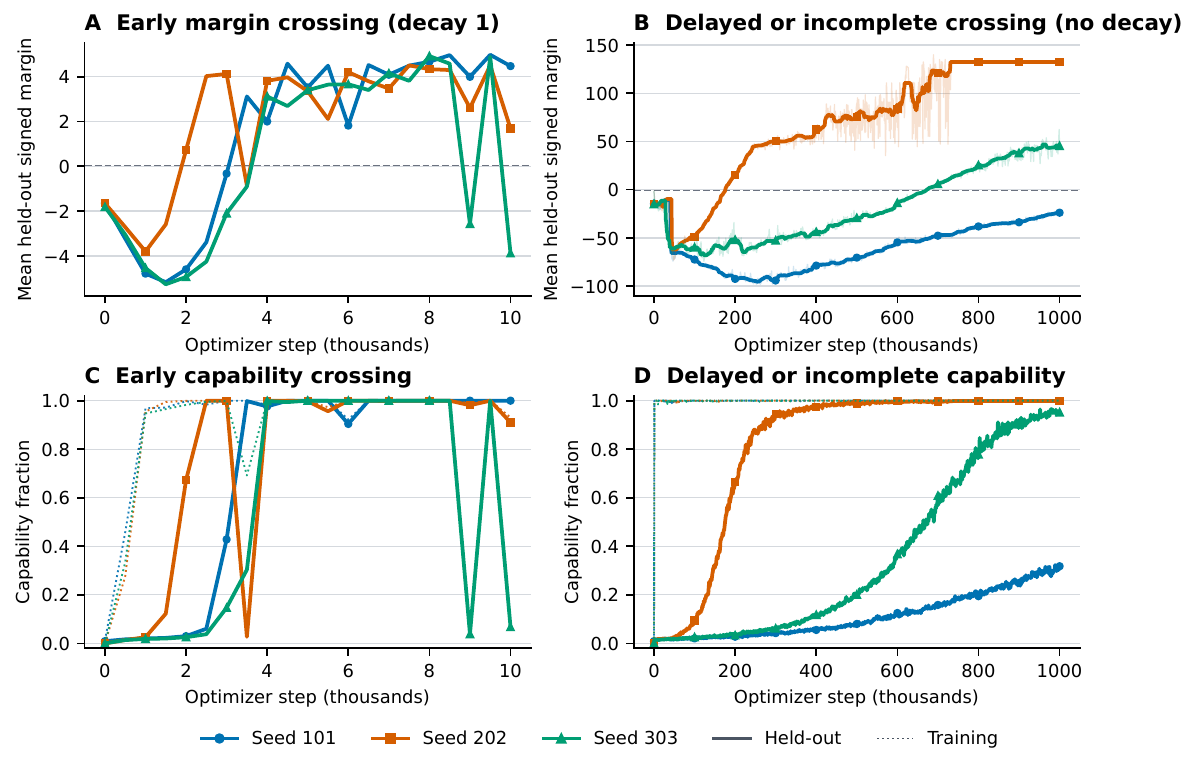}
\caption{Fixed bridges, different temporal orders. The task, split, model, and seeds are identical across optimization regimes. (A,B) Mean held-out signed margin; zero is the population decision boundary. The no-decay panel retains raw 1,000-update evaluations as faint lines and emphasizes centered 21,000-update rolling medians with truncated edge windows. (C,D) Training capability is dotted and held-out capability is solid; these curves are unsmoothed. With decay 1, margin and capability cross early. Without decay, the readout makes a long negative excursion, then crosses after hundreds of thousands of updates in two seeds and remains incomplete in the third.}
\label{fig:timing}
\end{figure}

To align with the classic long-delay benchmark of \citet{power2022grokking}, the timing control switches from multiplication to their source-ordered division task; the bridge structure remains fixed across all six runs while the continuous readout follows different time courses. With weight decay 1, mean held-out margins are still negative at step 1,000 ($-4.79$, $-3.80$, and $-4.54$), then become positive by the persistent training-interpolation events at steps 3,500, 2,500, and 4,000 ($+3.12$, $+4.03$, and $+3.12$). H50 occurs at steps 3,500, 2,000, and 4,000, so the matched H50$-$T100 delays are 0, $-500$, and 0. Seed 101 later collapses to $16.82\%$ training and $14.30\%$ held-out accuracy, while seeds 202 and 303 finish at $99.79/99.18\%$ and $100/100\%$ train/held-out accuracy. The population boundary is crossed during the same early phase as the training boundary, without a long Grokking delay (Figure~\ref{fig:timing}A,C).

Without weight decay, all three seeds reach exact training interpolation by step 2,000, but the held-out readout first moves away from its boundary. At step 100,000, mean held-out margins are $-74.84$, $-49.38$, and $-53.72$. Seeds 202 and 303 subsequently reverse and cross zero near their H50 events at steps 176,000 and 671,000, producing T100--H50 separations of 174,000 and 669,000 steps; H95 follows at 329,000 and 978,000. Seed 101 reverses only partially and remains at mean margin $-23.85$ and held-out capability $0.318$ after one million steps. Two seeds therefore realize delayed, preserving crossings, while the third remains incomplete within the horizon (Figure~\ref{fig:timing}B,D). The experiment holds the algebraic bridges fixed and changes when their population readout crosses zero. Grokking is this same capability formation in its delayed, preserving temporal form; weight decay is neither necessary for it nor a separate mechanism that creates the capability.

\section{Conclusion}
\label{sec:conclusion}

The experiments identify one process at three levels. At the structural level, intact ACBs produce a positive true-answer score and margin shift in every run and 12/12 H99 events, while zero-ACB and random-label controls produce negative shifts and 0/24 H99 events. Counterfactual ACBs preserve the coherent bridge system and redirect held-out acquisition toward a systematically wrong but bridge-consistent multiplication table. At the internal level, a redundant family of known ACBs already selects its compatible solution across the entire held-out population when the training set first interpolates; ordinary shared updates then align the direct readout to this algebraically fixed ordering until signed margins cross zero and capabilities form. At the temporal level, a fixed bridge structure can cross early, cross after a long negative excursion, or remain below zero within the training horizon as the optimization path changes. Grokking is the special order in which fitted targets come first, the same held-out capability boundary crosses much later, and the fitted behavior remains available. The no-decay intervention shows that this order does not require weight decay. This instantiates the TLI sequence from update to response, readout, and capability crossing, and identifies algebraic coherence as the source of population direction. The results are confined to exact algebraic tables; whether analogous coherent constraint structures organize natural-language or perceptual generalization remains an open question.

\paragraph{Evidence and reproducibility.}
The protocols, split manifests, 54 reported training runs, all 48 multiplication endpoint readout evaluations, the 12-run transpose-transfer ledger, the nine-run bridge-direction audit, the 12-run counterfactual direction audit over 121 checkpoints, three exact dense replays containing 1,083 full-population evaluations, 45 path-consensus stage measurements, checkpoints, optimizer and RNG states, target trajectories, figure-source tables, execution logs, and validation reports are preserved. All source-checkpoint and output-array hashes match, and the experiment validators return \texttt{PASS} with zero integrity errors.

\bibliography{references}

\begin{thebibliography}{8}
\providecommand{\natexlab}[1]{#1}
\providecommand{\url}[1]{\texttt{#1}}
\expandafter\ifx\csname urlstyle\endcsname\relax
  \providecommand{\doi}[1]{doi: #1}\else
  \providecommand{\doi}{doi: \begingroup \urlstyle{rm}\Url}\fi

\bibitem[Barak et~al.(2022)Barak, Edelman, Goel, Kakade, Malach, and
  Zhang]{barak2022hidden}
Boaz Barak, Benjamin~L. Edelman, Surbhi Goel, Sham Kakade, Eran Malach, and
  Cyril Zhang.
\newblock Hidden progress in deep learning: {SGD} learns parities near the
  computational limit.
\newblock In \emph{Advances in Neural Information Processing Systems}, 2022.

\bibitem[Gromov(2023)]{gromov2023grokking}
Andrey Gromov.
\newblock Grokking modular arithmetic.
\newblock \emph{arXiv preprint arXiv:2301.02679}, 2023.

\bibitem[Liu et~al.(2022)Liu, Kitouni, Nolte, Michaud, Tegmark, and
  Williams]{liu2022towards}
Ziming Liu, Ouail Kitouni, Niklas Nolte, Eric~J. Michaud, Max Tegmark, and Mike
  Williams.
\newblock Towards understanding grokking: An effective theory of representation
  learning.
\newblock In \emph{Advances in Neural Information Processing Systems}, 2022.

\bibitem[Merrill et~al.(2023)Merrill, Tsilivis, and Shukla]{merrill2023tale}
William Merrill, Nikolaos Tsilivis, and Aman Shukla.
\newblock A tale of two circuits: Grokking as competition of sparse and dense
  subnetworks.
\newblock In \emph{ICLR Workshop on Mathematical and Empirical Understanding of
  Foundation Models}, 2023.

\bibitem[Nanda et~al.(2023)Nanda, Chan, Lieberum, Smith, and
  Steinhardt]{nanda2023progress}
Neel Nanda, Lawrence Chan, Tom Lieberum, Jess Smith, and Jacob Steinhardt.
\newblock Progress measures for grokking via mechanistic interpretability.
\newblock In \emph{International Conference on Learning Representations}, 2023.

\bibitem[Power et~al.(2022)Power, Burda, Edwards, Babuschkin, and
  Misra]{power2022grokking}
Alethea Power, Yuri Burda, Harri Edwards, Igor Babuschkin, and Vedant Misra.
\newblock Grokking: Generalization beyond overfitting on small algorithmic
  datasets.
\newblock \emph{arXiv preprint arXiv:2201.02177}, 2022.

\bibitem[Varma et~al.(2024)Varma, Shah, Kenton, Kram{\'a}r, and
  Kumar]{varma2024explaining}
Vikrant Varma, Rohin Shah, Zachary Kenton, J{\'a}nos Kram{\'a}r, and Ramana
  Kumar.
\newblock Explaining grokking through circuit efficiency.
\newblock In \emph{International Conference on Learning Representations}, 2024.

\bibitem[Wang(2026)]{anonymous2027tli}
Mian Wang.
\newblock Unified dynamics of training, learning, inference, and reinforcement
  in neural networks.
\newblock \emph{arXiv preprint arXiv:2611.01345}, 2026.

\end{thebibliography}
\bibliographystyle{tmlr}
\appendix
\small

\section{Aggregate Relation Ledger}
\label{app:aggregate-ledger}

\begin{table}[H]
\centering
\small
\caption{Complete convergence ledger for the primary relation intervention. Final values are medians [ranges] over 12 runs.}
\label{tab:aggregate-ledger}
\vspace{0.4em}
\begin{tabular}{lrrrr}
\toprule
Condition & Runs & H99 & Final train & Final $C$ \\
\midrule
Intact ACBs & 12 & 12/12 & 1.0000 [0.9989, 1.0000] & 1.0000 [0.9943, 1.0000] \\
Zero ACBs & 12 & 0/12 & 1.0000 [0.9909, 1.0000] & 0.0230 [0.0206, 0.0965] \\
Random labels & 12 & 0/12 & 0.9986 [0.2411, 1.0000] & 0.0100 [0.0091, 0.0123] \\
\bottomrule
\end{tabular}
\end{table}

\section{Counterfactual Bridge-Direction Ledger}
\label{app:counterfactual-direction}

The counterfactual map in Equation~\ref{eq:counterfactual-map} fixes 289 held-out labels and changes 4,416. The table evaluates every final model against both label systems. ``Wrong among acquired'' is the fraction of counterfactual-correct targets whose counterfactual label differs from the ordinary product; it is computed only over targets the model has acquired.

\begin{table}[H]
\centering
\scriptsize
\setlength{\tabcolsep}{2.7pt}
\caption{Complete counterfactual bridge-direction ledger. H99 requires three consecutive evaluations at or above $99\%$ counterfactual capability; Wrong is computed among acquired targets.}
\label{tab:counterfactual-direction}
\vspace{0.4em}
\begin{minipage}[t]{0.49\linewidth}
\centering
\begin{tabular}{rrlrrrr}
\toprule
Width & Seed & H99 & $C_{\phi}$ & $C_{\times}$ & $N_{\phi}$ & Wrong \\
\midrule
16  & 101 & yes & 1.0000 & 0.0614 & 4,705 & 93.86\% \\
16  & 202 & yes & 0.9983 & 0.0612 & 4,697 & 93.87\% \\
16  & 303 & yes & 1.0000 & 0.0614 & 4,705 & 93.86\% \\
32  & 101 & no  & 0.9991 & 0.0614 & 4,701 & 93.85\% \\
32  & 202 & no  & 0.5082 & 0.0499 & 2,391 & 91.43\% \\
32  & 303 & no  & 0.7090 & 0.0570 & 3,336 & 92.75\% \\
\bottomrule
\end{tabular}
\end{minipage}\hfill
\begin{minipage}[t]{0.49\linewidth}
\centering
\begin{tabular}{rrlrrrr}
\toprule
Width & Seed & H99 & $C_{\phi}$ & $C_{\times}$ & $N_{\phi}$ & Wrong \\
\midrule
64  & 101 & yes & 1.0000 & 0.0614 & 4,705 & 93.86\% \\
64  & 202 & yes & 1.0000 & 0.0614 & 4,705 & 93.86\% \\
64  & 303 & yes & 1.0000 & 0.0614 & 4,705 & 93.86\% \\
128 & 101 & yes & 1.0000 & 0.0614 & 4,705 & 93.86\% \\
128 & 202 & yes & 1.0000 & 0.0614 & 4,705 & 93.86\% \\
128 & 303 & yes & 1.0000 & 0.0614 & 4,705 & 93.86\% \\
\bottomrule
\end{tabular}
\end{minipage}
\end{table}

The registered 30,000-update endpoint is reported independently of direction. Three width-32 runs do not satisfy persistent H99 within the horizon, but their acquired targets still follow the counterfactual bridge solution. The checkpoint audit retains all 121 distinct saved states rather than selecting successful endpoints.

\section{Population Functional-Readout Ledger}
\label{app:constraint-ledger}

\begin{table}[H]
\centering
\small
\caption{Dense population functional-readout replay from T100 to H95. The formation cohort contains targets incorrect at T100 and correct at H95.}
\label{tab:population-readout-ledger}
\vspace{0.4em}
\begin{tabular}{rrrrrr}
\toprule
Seed & T100 $C$ & H95 $C$ & Median $\Delta s$ & Median $\Delta m$ & Cohort with $\Delta s>0$ \\
\midrule
101 & 0.3881 & 0.9819 & $+3.304$ & $+10.718$ & 2,794/2,794 \\
202 & 0.4814 & 0.9526 & $+1.840$ & $+7.668$ & 2,217/2,217 \\
303 & 0.4036 & 0.9732 & $+3.159$ & $+10.085$ & 2,680/2,680 \\
\bottomrule
\end{tabular}
\end{table}

\begin{table}[H]
\centering
\small
\caption{Model-predicted ACB consensus and direct held-out alignment. Path consensus is constructed from 64 fixed training paths per held-out target without using its label.}
\label{tab:constraint-ledger}
\vspace{0.4em}
\begin{tabular}{rrrrrr}
\toprule
Seed & T100 path max & T100 direct $C$ & T100 JS & H95 direct $C$ & H95 JS \\
\midrule
101 & 0.9606 & 0.3881 & 0.4054 & 0.9819 & 0.0155 \\
202 & 0.9941 & 0.4814 & 0.3582 & 0.9526 & 0.0373 \\
303 & 0.9418 & 0.4036 & 0.3962 & 0.9732 & 0.0209 \\
\bottomrule
\end{tabular}
\end{table}

\section{Bridge-Consensus Direction Audit}
\label{app:bridge-direction-audit}

The archived T100 closure arrays permit a direct audit of why the bridge-conditioned readout has the correct direction. Each row retains all 4,705 held-out targets. ACB top true is the fraction whose 64-path consensus assigns maximum probability to the true product; ACB $p(y)$ and ACB max wrong are the corresponding mean consensus masses.

\begin{table}[H]
\centering
\small
\caption{Bridge consensus selects the true product before direct population capability is complete.}
\label{tab:bridge-direction-audit}
\vspace{0.4em}
\begin{tabular}{rrrrrr}
\toprule
Width & Seed & ACB top true & ACB $p(y)$ & ACB max wrong & Direct $C$ \\
\midrule
32  & 101 & 1.0000 & 0.9728 & 0.00645 & 0.7779 \\
32  & 202 & 1.0000 & 0.9097 & 0.02587 & 0.4616 \\
32  & 303 & 1.0000 & 0.8359 & 0.04862 & 0.6536 \\
64  & 101 & 1.0000 & 0.9606 & 0.00459 & 0.3881 \\
64  & 202 & 1.0000 & 0.9941 & 0.00101 & 0.4814 \\
64  & 303 & 1.0000 & 0.9418 & 0.01001 & 0.4036 \\
128 & 101 & 1.0000 & 0.9983 & 0.00021 & 0.4939 \\
128 & 202 & 1.0000 & 0.9961 & 0.00046 & 0.4884 \\
128 & 303 & 1.0000 & 0.9983 & 0.00023 & 0.9953 \\
\bottomrule
\end{tabular}
\end{table}

The direct readout may therefore remain wrong even when the known-path system already selects the correct answer with a large probability gap. In the three primary width-64 runs, the identity of the strongest incorrect numeric answer changes for $92.07\%$, $90.86\%$, and $90.03\%$ of targets between T100 and H95. The competitor is a moving maximum over incorrect answer classes; capability formation is the later reversal of the correct-versus-maximum ordering.

\section{Fixed-Model Timing Ledger}
\label{app:timing-ledger}

\begin{table}[H]
\centering
\scriptsize
\setlength{\tabcolsep}{5.5pt}
\caption{Events on the same fixed division task, model architecture, split, and seed identities. A dash denotes no persistent event within the horizon.}
\label{tab:timing-ledger}
\vspace{0.4em}
\begin{tabular}{llrrrrrr}
\toprule
Regime & Seed & T100 & H50 & H95 & H50$-$T100 & Final train & Final held-out \\
\midrule
Decay 1 & 101 & 3,500 & 3,500 & 3,500 & 0 & 16.82\% & 14.30\% \\
Decay 1 & 202 & 2,500 & 2,000 & 4,000 & $-500$ & 99.79\% & 99.18\% \\
Decay 1 & 303 & 4,000 & 4,000 & 4,000 & 0 & 100.00\% & 100.00\% \\
No decay & 101 & 1,000 & -- & -- & -- & 100.00\% & 31.79\% \\
No decay & 202 & 2,000 & 176,000 & 329,000 & 174,000 & 100.00\% & 99.87\% \\
No decay & 303 & 2,000 & 671,000 & 978,000 & 669,000 & 100.00\% & 95.19\% \\
\bottomrule
\end{tabular}
\end{table}

The decay-1 seed-101 run crosses early and later collapses; it therefore supplies an early-crossing but non-preserving trajectory. The two supported no-decay runs preserve complete training accuracy while held-out capability crosses much later.

\section{Incidence-Blocked Split Construction}
\label{app:blocked-construction}

Let $5$ generate $\mathbb Z_{97}^{*}$ and write $\lambda(x)=\log_{5}x\in\mathbb Z_{96}$ for $x\ne0$. Define
\begin{equation}
L(a)=
\begin{cases}
\lambda(a)\bmod2, & a\ne0,\\
0, & a=0,
\end{cases}
\qquad
R(b)=
\begin{cases}
\mathbf 1\!\left\{\lambda(b)\bmod4\in\{0,1\}\right\}, & b\ne0,\\
0, & b=0,
\end{cases}
\end{equation}
and place $(a,b)$ in training exactly when $L(a)\ne R(b)$. The training-incidence graph is the disjoint union of the complete bipartite components $L^{-1}(0)\times R^{-1}(1)$ and $L^{-1}(1)\times R^{-1}(0)$. Every held-out pair has equal group labels, so its endpoints lie in different training components and no length-three training path connects them.

For each nonzero answer $c=5^k$, its 96 factorizations are $(5^i,5^{k-i})$ for $i\in\mathbb Z_{96}$; exactly 48 satisfy $L(5^i)\ne R(5^{k-i})$. Answer zero contributes 48 training pairs with $a=0$ and 48 with $b=0$, while $(0,0)$ is held out. Hence the split contains 4,704 training pairs, every operand occurs 48 or 49 times, answer zero occurs 96 times, and every nonzero answer occurs exactly 48 times.

\section{Registered Model and Optimization Configurations}
\label{app:configurations}

All reported models are two-layer, four-head, post-norm decoder Transformers with zero dropout. Every run uses seeds 101, 202, and 303, learning rate $10^{-3}$, $(\beta_1,\beta_2)=(0.9,0.98)$, $\epsilon=10^{-8}$, ten-step linear warmup, batch size 512, and without-replacement permutation batches. Training never stops on accuracy.

\begin{table}[H]
\centering
\small
\caption{Complete model and optimization ledger for the 54 runs reported in the paper.}
\label{tab:configuration-ledger}
\vspace{0.4em}
\begin{tabular}{llllrrr}
\toprule
Experiment & Task & Widths & Optimizer & Decay & Updates & Eval interval \\
\midrule
Relation intervention & multiplication & 16, 32, 64, 128 & AdamW & 0.1 & 30,000 & 500 \\
Counterfactual ACBs & multiplication & 16, 32, 64, 128 & AdamW & 0.1 & 30,000 & 500 \\
Early timing & division & 128 & AdamW & 1.0 & 100,000 & 500 \\
Long timing & division & 128 & AdamW/Adam & 0 & 1,000,000 & 1,000 \\
\bottomrule
\end{tabular}
\end{table}

\end{document}